\documentclass[10pt]{article}

\usepackage[letterpaper,margin=1in]{geometry}
\usepackage{graphicx}
\usepackage{multicol,multirow}
\usepackage{amsmath,amssymb,amsfonts}
\usepackage[T1]{fontenc}
\usepackage{newtxtext}
\usepackage{newtxmath}
\usepackage{textcomp}
\usepackage{booktabs}
\usepackage{xcolor}
\usepackage{siunitx}
\usepackage[labelfont=bf,labelsep=period,textformat=period,font=small]{caption}
\usepackage{authblk}

\usepackage[style=authoryear-comp,backend=biber,natbib,maxcitenames=2,
  maxbibnames=99,date=year,giveninits=true,terseinits=true,uniquename=init,
  dashed=false,uniquelist=minyear]{biblatex}
\usepackage[colorlinks,allcolors=blue]{hyperref}
\hypersetup{pdftitle={Real-time estimation of vertical ground reaction force
  from a 3D-printed piezoelectret insole using causal nonlinear regression},
  pdfauthor={Omid Mohseni, Julian Seiler, Mark Suppelt, Bastian Latsch,
  Mario Kupnik}}

\newcommand{\FIG}[2]{\centering #1\par #2}
\newcommand{\TBL}[2]{\centering #1\par #2}
\newcommand{\TCH}[1]{#1}
\newcommand{\botrule}{\bottomrule}
\newenvironment{Backmatter}{%
  \renewcommand{\paragraph}[1]{\par\medskip\noindent\textbf{##1.}\space}}{}

\title{Real-time estimation of vertical ground reaction force from a
3D-printed piezoelectret insole using causal nonlinear regression}

\author[1,2]{Omid Mohseni}
\author[2]{Julian Seiler}
\author[2]{Mark Suppelt}
\author[2]{Bastian Latsch}
\author[2]{Mario Kupnik}
\affil[1]{Assistive Intelligent Robotics Laboratory, Department of Artificial
Intelligence in Biomedical Engineering, Friedrich-Alexander-Universit\"at
Erlangen-N\"urnberg, Erlangen, Germany. Corresponding author: Omid Mohseni,
\href{mailto:omid.mohseni@fau.de}{omid.mohseni@fau.de}}
\affil[2]{Measurement and Sensor Technology Group, Technische Universit\"at
Darmstadt, Darmstadt, 64283, Germany}
\date{}

\begin{document}

\maketitle

\begin{abstract}
Wearable measurement of the vertical ground reaction force (GRF) is critical for
gait assessment outside the laboratory and for real-time control of robots and
assistive devices. Most insole-based estimators map each complete step to a
force curve and therefore cannot run inside a control loop. We present a causal
estimator for a low-cost 3D-printed insole with four piezoelectret sensors that
estimates the vertical GRF at every sample, without stride segmentation or
gait-phase information. Because piezoelectrets respond to the rate of change of
force, the features were derived from this principle, most importantly trailing
integrals of the sensor voltage. Three linear and five nonlinear regressors
were compared on treadmill walking of a participant at five speeds, within each
speed, across speeds, and at a speed excluded from training. Given identical
memory, every nonlinear model outperformed every linear one, the best by more
than a factor of two within speed. A random forest reached \SI{6.3}{\percent}
relative root-mean-square error within speed, below the \SI{9.2}{\percent} of
our earlier whole-stride neural network, and \SI{16.4}{\percent} at the
excluded speed. A 61-term polynomial reached \SI{8.5}{\percent}, a size suited
to a microcontroller. In a feature study with three estimators, trailing
integrals were the most valuable block, and \SI{800}{\milli\second} of history
sufficed. With settled input filters, the estimate was valid \SI{0.8}{\second}
after switch-on, and data losses up to \SI{20}{\milli\second} had negligible
effect. Physics-derived features allow a printed insole to supply the vertical
GRF in the form a wearable controller needs.
\end{abstract}

\section{Introduction}
\label{sec:intro}

Ground reaction forces (GRFs) describe the mechanical interaction between the
body and its environment, and the vertical component carries the load that the
limb supports during stance. In clinical and sports assessment, the GRF
characterizes gait and balance in conditions such as
stroke and Parkinson's
disease \citep{ma2016human,alam2017vertical,boehm2016post,shiozawa2026foot},
quantifies joint loading during daily activities \citep{castellaz2025estimating},
tracks and guides recovery after knee
surgery \citep{pietrosimone2019walking,bjornsen2025peak}, and is studied as a
risk factor for running injuries \citep{vanderworp2016runners}. In assistive
and rehabilitation devices, it serves as a feedback or timing signal for
prostheses \citep{azimi2018robust,gehlhar2022powered},
exoskeletons \citep{divekar2020potential,demiguel2023control}, and robotic
walking aids \citep{razavi2026leveraging}. In robotics, it drives the control of
legged robots and bio-inspired gait
controllers \citep{owaki2013simple,Koseki2025concerted,mohseni2022unified,vanhauwermeiren2025tactile}.
Control applications need the force continuously and with little delay, and
assessment applications need it over long recordings outside the laboratory,
yet the reference instruments, force plates and instrumented treadmills, are
expensive and confined to the laboratory \citep{ancillao2018indirect}.

Each portable alternative involves a trade-off. Inertial measurement units infer
force through an assumed dynamic model \citep{ren2008whole}, and wearable load
cells measure it directly but are bulky and can alter
gait \citep{liedtke2007evaluation,veltink2005ambulatory}. Sensorized insoles
interfere least with the
wearer \citep{shahabpoor2017measurement,chen2022plantar,latsch2025sensor},
alone or combined with inertial
sensors \citep{castellaz2024estimating,castellaz2025estimating}, but their
sensors cover only part of the plantar surface, so the GRF has to be estimated
from their signals \citep{latsch2025sensor}. Both system
identification \citep{willemstein2025feasibility,shahabpoor2018real} and machine
learning \citep{choi2018design,jacobs2015estimation,oubre2021estimating,yabu2023estimation,weidensager2024estimating}
have been used for such estimation. The sensing element shapes the task.
Force-sensitive resistors hold a static load but saturate at moderate forces
and degrade with repeated loading, whereas piezoelectric elements respond
strongly to dynamic loading but cannot measure a sustained
load \citep{seco2025static}. Piezoelectrets, charged cellular polymers that are
soft, light, and printable at low cost \citep{bauer2004ferroelectrets}, belong
to the second group, because their output follows the rate of change of force
rather than force itself. This transduction is understood physically, so the
signal transformation an estimator needs, here an integration, can be derived
from the sensor physics instead of being learned from data by a general-purpose
model such as a neural network.

How the estimator treats time matters as much. A dense capacitive insole
calibrated with a static model was accurate while standing but not during
walking, and its authors proposed a dynamic sensor model as a
remedy \citep{sorrentino2020novel}. Most recent estimators instead cut the signal
into steps, resample each step to a fixed length, and use the whole step to
estimate its force
curve \citep{rosquist2017estimation,honert2022estimating,hajizadeh2023predicting,yamaguchi2023prediction,carter2024consumer},
in several cases with bidirectional recurrent
networks \citep{honert2022estimating,carter2024consumer}, or they map
multi-second windows of zero-lag-filtered signals to force
sequences \citep{donahue2023estimation}. Such estimators cannot run inside a
control loop, and estimators designed to run sample by sample remain
rare \citep{han2020soft,sun2023real}. Our earlier work shares this limitation.
We developed a polylactic acid (PLA) insole with four monolithically 3D-printed
piezoelectret sensors that detects gait events reliably \citep{latsch20243d},
and a compact convolutional neural network (CNN) that reconstructs the vertical
GRF from its four channels \citep{mohseni2025ferroelectret}. The CNN received one
complete stride, resampled to 1000 samples from one heel strike to the next, and
returned the force at the same 1000 instants. It therefore needed the stride to
end before producing any output. Moreover, because the $k$-th output always
corresponded to the same fraction of the gait cycle, the network knew the gait
phase of every output without having to infer it from the sensors.

\begin{figure}[t]
\FIG{\includegraphics[width=\textwidth]{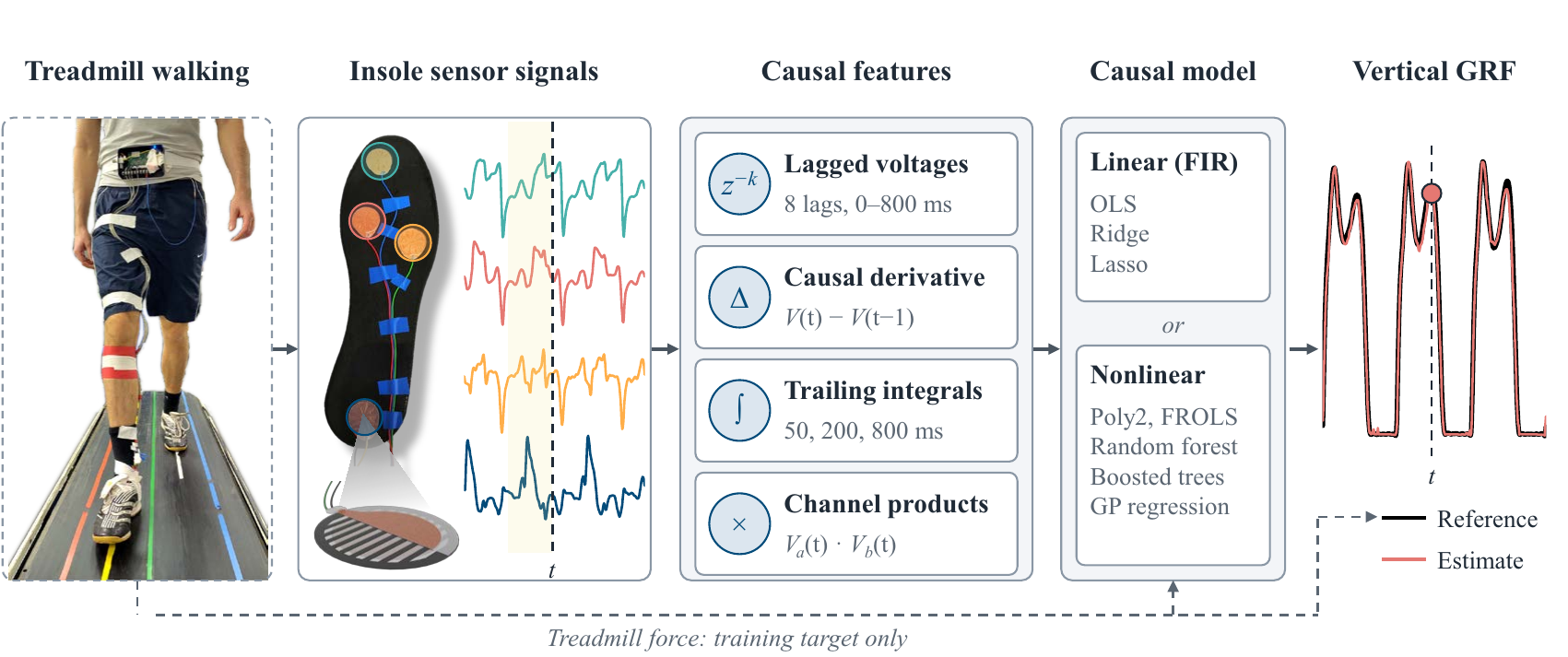}}
{\caption{Overview of the causal estimation pipeline. The participant walked on
an instrumented treadmill wearing the 3D-printed piezoelectret insole on the
right foot, with sensors at the hallux, the first metatarsal head (medial
forefoot), the fifth metatarsal head (lateral forefoot), and the calcaneus
(heel). The sensor voltages are plotted over three strides at
\SI{100}{\percent} of the preferred walking speed, in the colors of the sensor
outlines. To estimate the force at the instant $t$ (dashed line), the model may
use only the shaded window. Causal features are computed from this window. A linear
finite-impulse-response model (ordinary least squares, ridge, or lasso) or a
nonlinear model (second-order polynomial, forward-regression orthogonal least
squares, random forest, gradient-boosted trees, or Gaussian process regression)
maps the features to the vertical GRF at $t$. The dot marks the sample estimated
at $t$. The treadmill force serves only as the training target and is never a
model input (dashed path)}
\label{fig:overview}}
\end{figure}

In this study we remove these restrictions. The vertical GRF is estimated at
every sample from the preceding \SI{800}{\milli\second} of the four
piezoelectret signals, with no stride segmentation, no gait-phase information,
and no future data (Figure~\ref{fig:overview}). This is the form in which a
prosthesis or exoskeleton controller can use the force, and the estimator is
real-time in the sense that each estimate uses only samples already received
and is computed well within one sampling interval. Because the piezoelectret
responds to the rate of change of force, we derived the input features from the
sensor physics and tested three hypotheses that follow from it. First,
nonlinear estimators outperform linear dynamic models given identical memory.
Second, trailing integrals of the sensor voltage contribute more than any other
feature block, whereas an explicit derivative is redundant. Third, a causal
window shorter than one stride suffices. Testing these hypotheses with eight
estimators, including at a walking speed excluded from training, shows what a
causal insole estimator needs, and the results translate into recommendations
for force sensing with rate-sensitive wearable sensors.

\section{Materials and methods}
\label{sec:methods}

\subsection{Insole and experimental protocol}
Four 3D-printed piezoelectret sensors were monolithically integrated into a PLA
insole at the calcaneus (heel), the fifth metatarsal head (lateral forefoot),
the first metatarsal head (medial forefoot), and the hallux (toe), as shown in
Figure~\ref{fig:overview}. These are the four most common sensor locations in
insoles, and together they span the anterior-posterior and medial-lateral axes
of the foot \citep{latsch2025sensor}. Sensor design, fabrication, and
characterization are described in detail by \citet{latsch20243d}.

A participant (male, 31 years, \SI{176}{\centi\meter}, \SI{69}{\kilo\gram},
body weight \SI{677}{\newton}) walked on an instrumented treadmill wearing the
insole on the right foot at five speeds, namely 50, 75, 100, 125, and
\SI{150}{\percent} of the preferred walking speed (PWS,
\SI{1.3}{\meter\per\second}). The recording lasts \SI{620}{\second} and is
publicly available \citep{latsch2024dataset}.

The insole was sampled at \SI{500}{\hertz}. Sensor channels were high-pass
filtered at \SI{0.1}{\hertz} to remove piezoelectric charge drift and low-pass
filtered at \SI{20}{\hertz}, using second-order Butterworth filters applied in
the forward direction only, because a zero-phase filter would use future
samples. The treadmill force, which serves only as the training target, was
low-pass filtered at \SI{20}{\hertz} in both directions to keep it aligned in
time with the sensor signals. Throughout, $y(t)$ denotes this measured vertical
GRF and $\hat{y}(t)$ the estimate from the insole.

Strides were detected as successive upward crossings of a \SI{20}{\newton}
threshold in the treadmill's vertical GRF, which yielded 74, 93, 104, 116, and
124 strides at 50 to \SI{150}{\percent} PWS. Stride boundaries were used only to
group cross-validation folds. No model received the stride index, the elapsed
time within a stride, or the gait phase.

\subsection{Problem formulation}
Let $V_c(t)$, $c \in \{1,\dots,4\}$, denote the four sensor voltages, collected
in the vector $\mathbf{V}(t) = [V_1(t), \dots, V_4(t)]^{\top}$, and $y(t)$ the
measured vertical GRF. We seek
\begin{equation}
\hat{y}(t) = f\!\left(\mathbf{V}(t), \mathbf{V}(t-1), \dots, \mathbf{V}(t-L)\right),
\label{eq:causal}
\end{equation}
an estimate that depends on all four channels but only on a finite window of
past sensor data of length $L$.

\subsection{Feature construction}
\label{sec:features}

\begin{table}[t]
\tabcolsep=0pt
\TBL{\caption{Causal feature blocks evaluated at every time step. One sample
corresponds to \SI{2}{\milli\second} at the \SI{500}{\hertz} sampling rate.
Lags and windows are given in samples, with the equivalent duration in
parentheses. The four blocks together give 58 features, to which belt speed was
appended as a 59th feature for the pooled and unseen-speed
protocols\label{tab:features}}}
{\begin{tabular*}{\textwidth}{@{\extracolsep{\fill}}llc@{}}\toprule
\TCH{Block} & \TCH{Definition} & \TCH{Count} \\\midrule
Lagged voltages & $V_c(t-k)$, $k \in \{0,2,5,12,30,70,170,400\}$ & 32 \\
                & \quad (0 to \SI{800}{\milli\second}, logarithmically spaced) & \\
Causal derivative & $V_c(t)-V_c(t-1)$ & 4 \\
Trailing integrals & $\frac{1}{W}\sum_{i=0}^{W-1} V_c(t-i)$, $W \in \{25,100,400\}$ & 12 \\
                   & \quad (50, 200, \SI{800}{\milli\second}) & \\
Channel interactions & $V_a(t)\,V_b(t)$, $a \le b$ & 10 \\\midrule
\textbf{Total} & & \textbf{58} \\
\botrule
\end{tabular*}}
\end{table}

\paragraph{Lagged voltages}
The first block of features (Table~\ref{tab:features}) contains the voltage of
each channel at the current instant and at seven earlier instants (lags), 2 to
400 samples in the past, so that the oldest value lies \SI{800}{\milli\second}
back. The spacing is logarithmic because the signals are band-limited to
\SI{20}{\hertz}, so adjacent samples are nearly redundant. Tapped delays of past
input were also used by a time-delay recurrent network for soft capacitive GRF
sensors \citep{han2020soft}.

\paragraph{Causal derivative}
The second block is the backward difference of each channel, which, unlike a
centered difference, needs no future sample.

\paragraph{Trailing integrals}
The third block is a trailing moving average of each channel over three window
lengths. A piezoelectret generates a charge $Q = d_{33} F$ in response to an
applied force $F$, where $d_{33}$ is the piezoelectric coefficient. The insole
measures the voltage across a large shunt resistance at the input of the
measurement circuit \citep{latsch20243d}, so that, to first order,
\begin{equation}
V(t) \;\approx\; Z\, d_{33}\, \frac{\mathrm{d}F}{\mathrm{d}t},
\label{eq:piezo}
\end{equation}
where $Z$ is the equivalent input impedance of the read-out. This relation
holds for frequencies below the corner frequency
$f_g = 1/(2\pi R_s C)$ of the read-out, where $R_s$ is the shunt resistance and
$C$ the combined capacitance of sensor, cable, and input stage. Above $f_g$ the
output follows the force itself. Equation~\eqref{eq:piezo} serves only to
motivate the integral features, not as a model the estimator inverts.
Recovering force from a force-rate signal requires integration. A trailing
average over $W$ samples is a windowed integral divided by the window length,
and three window lengths let the estimator select its own effective
integration time.

\paragraph{Channel interactions}
The fourth block contains the ten distinct products of pairs of channels
evaluated at the current instant, comprising six cross terms and four squares.
Load transfers between regions of the foot during stance, so the total force
depends on combinations of channels. An additive model cannot distinguish a
heel signal occurring alone from the same signal occurring while the forefoot is
also loaded, and the products give the linear estimators access to that
structure. No feature encodes the gait phase or resets at a gait event.

\subsection{Regression models}
\label{sec:models}
We compared three linear and five nonlinear choices of $f$ in
Equation~\eqref{eq:causal}, all on identical features and
identical splits, so that the contribution of nonlinearity could be isolated.

\paragraph{Linear estimators}
Ordinary least squares (OLS), ridge regression \citep{hoerl1970ridge}, and
lasso \citep{tibshirani1996regression} were fitted to the same 58 features as
every other estimator. Acting on lagged inputs without output feedback, they
are finite-impulse-response (FIR) dynamic models with the same
\SI{800}{\milli\second} horizon as the nonlinear estimators. Ridge addresses the
strong collinearity of neighboring lags, and lasso drives coefficients to zero
and so reports which features it needs.

\paragraph{Polynomial models}
A full degree-two expansion of the 58 features, comprising the original terms
and all 1711 pairwise products, was fitted by ridge regression and is denoted
Poly2. Without output feedback, this is a polynomial nonlinear
finite-impulse-response (NFIR) model, nonlinear in the signals but linear in
its parameters, so it is solved by linear algebra. A sparse variant, denoted
FROLS, retains the same basis but selects 60 terms by forward-regression
orthogonal least squares \citep{chen1989orthogonal}, which at each step adds the
candidate term that explains the largest share of the remaining variance.
Together with the intercept, the FROLS model has 61 terms.

\paragraph{Ensemble and kernel models}
A random forest \citep{breiman2001random}, denoted RF, averages 100 regression
trees, each fitted to a bootstrap resample of the training data with a random
subset of the features considered at every split. Trees fit a constant in each
region of the input space, which suits the distinct loading regimes within the
gait cycle. Gradient-boosted trees \citep{friedman2001greedy}, denoted GBT, fit
each new tree to the residual of its predecessors. Gaussian process
regression \citep{rasmussen2006gaussian}, denoted GPR, used a
squared-exponential kernel and a subset-of-regressors approximation with an
active set of 800 points, on training rows thinned uniformly so that the whole
gait cycle remained represented.

Standardization statistics and all hyperparameters were estimated on training
data only, using stride-grouped inner cross-validation. All models were
implemented in MATLAB R2026a (MathWorks, MA).

\paragraph{Block-oriented and linear dynamic models}
Hammerstein-Wiener models estimated the GRF well in the closest prior work on a
3D-printed insole \citep{willemstein2025feasibility}, and block-oriented models
outperformed linear models of up to fifth order for a single force-sensing
resistor \citep{saadeh2013identification}. We therefore also tested a
Hammerstein-Wiener model with piecewise-linear nonlinearities, an output-error
model, and an autoregressive model with exogenous inputs (ARX), all taking the
four sensor voltages directly as inputs. Inputs and reference were decimated to
\SI{100}{\hertz}, which the \SI{20}{\hertz} bandwidth permits and which keeps
the iterative estimation of these models tractable. Each model was estimated on
contiguous runs of training strides and evaluated by simulation over the whole
walking condition, scoring only the test strides. The state was never reset at
heel strike.

\subsection{Evaluation protocols and metrics}
We used three protocols of increasing difficulty. Under the
\textit{within-speed} protocol, five-fold cross-validation was applied inside
each speed (25 splits). Under the \textit{pooled} protocol, five-fold
cross-validation was applied across all speeds, with every speed represented in
the same proportion in each fold. Under the \textit{unseen-speed} protocol, the
models were trained on four speeds and tested on the fifth. Whole strides were
assigned to folds at random, and belt speed was an additional input under the
pooled and unseen-speed protocols. Because the causal window of a test stride
reaches into the preceding stride, which usually belongs to the training data,
the within-speed and pooled protocols were repeated with folds of contiguous
strides, removing from training every stride within \SI{800}{\milli\second} of
a test block. Because belt speed is not available outside the treadmill, the
pooled and unseen-speed protocols were also repeated without it.

To determine how much history the estimator needs, the within-speed evaluation
was repeated with every feature block truncated at a common horizon of 2, 24,
140, 340, 800, and \SI{1600}{\milli\second}. Because each horizon requires a
complete re-run of the cross-validation, this analysis used one representative
of each estimator family, namely ridge regression, Poly2, and RF. For the same
three estimators, the contribution of each feature block was assessed by adding
the blocks one at a time at the \SI{800}{\milli\second} horizon and, so that the
result does not depend on the order of addition, by removing each block in turn
from the full set. A leaky integral of each channel, a first-order low-pass with
a time constant of \SI{1.59}{\second} matched to the high-pass filter, was also
added to the full set to test whether history beyond the window helps, in
particular for the linear model. To check that
the eight sparse lags do not handicap the linear models, ridge regression and
RF were also fitted with a tap every \SI{8}{\milli\second} up to
\SI{800}{\milli\second} (430 features).

Metrics followed \citet{mohseni2025ferroelectret}, namely root-mean-square error
(RMSE), relative RMSE (rRMSE, normalized by the mean measured force), and the
coefficient of determination $R^2$, each averaged over the folds of a protocol.
Errors were also separated into stance, where $y \ge \SI{20}{\newton}$, and
swing. Variability is given as standard deviation (SD). Because the training
sets of different folds overlap, tests that treat folds as independent give
$p$ values that are too small \citep{nadeau2003inference}. We therefore compared
estimators with a paired bootstrap over test strides, resampling identically for
both estimators and recomputing the difference in fold-mean rRMSE 2000 times.
Two-sided $p$ values were Holm-Bonferroni corrected across the 28 pairs within
each protocol, with a significance level of 0.05. With 2000 resamples the
smallest attainable adjusted $p$ value is 0.014, so differences are also
reported with 95\,\% bootstrap intervals. The test captures variability across
test strides but not across training sets.

\subsection{Deployment analyses}
\label{sec:deploy-methods}
A wearable estimator has to deliver valid estimates soon after it is switched
on, and a wireless insole can lose data packets during transmission. We
therefore quantified the start-up delay and the tolerance to lost data for two
estimators, RF, the most accurate under the pooled and unseen-speed protocols
(Section~\ref{sec:rescomp}), and FROLS, the compact model suited to a
microcontroller. Only the test inputs were altered. These analyses used
within-speed folds formed from contiguous blocks of strides, so that each test
set is an uninterrupted stretch of walking. For start-up, the feature history
was emptied at one-second intervals throughout each test stretch, with the
filters already running, and the following \SI{8}{\second} were estimated. For
data loss, packets of 10 to \SI{200}{\milli\second} were removed from the raw
sensor stream about every \SI{2}{\second}, the last received sample was held in
their place, and the stream was passed through the full causal chain.

\section{Results}
\label{sec:results}

\subsection{Transduction behavior}
\begin{figure}[t]
\FIG{\includegraphics[width=\textwidth]{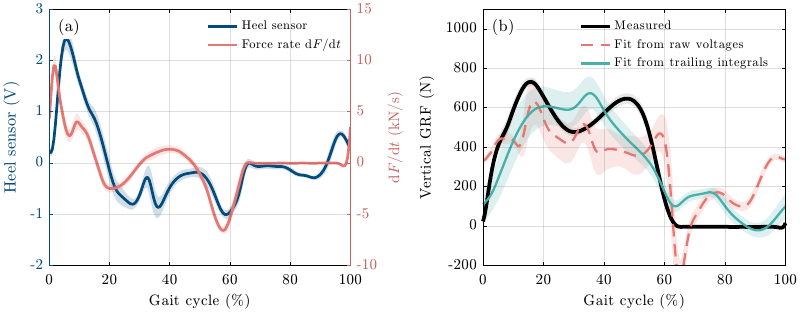}}
{\caption{Evidence that the piezoelectret output behaves as a force rate, shown
at \SI{100}{\percent} of the preferred walking speed as mean $\pm$ SD over all
104 strides. (a) Heel sensor output, left axis, against the time derivative of
the measured force, right axis. (b) Measured force compared with two linear
least-squares fits, one from the four raw voltages and one from their four
\SI{800}{\milli\second} trailing integrals. The integral representation follows
the double-hump profile far more closely. The fits show how much force-related
information each representation contains, not how accurately unseen strides
would be estimated}
\label{fig:physics}}
\end{figure}

Because the feature design rests on Equation~\eqref{eq:piezo}, we first checked
that the sensor output behaves as a force rate. We show the heel channel,
because the heel sensor is loaded largely alone during weight acceptance, so the
total vertical force is the closest available proxy for its local load. The
heel channel tracked the time derivative of the measured force
(Figure~\ref{fig:physics}a). The pointwise correlation was $r = 0.63$, and it
rose to $r = 0.80$ when the sensor signal was compared with the force rate
\SI{34}{\milli\second} earlier, a delay that includes the lag of the causal
input filter. To compare the two signal representations, we fitted the measured
force by linear least squares from the four raw voltages and from the four
\SI{800}{\milli\second} trailing integrals. These fits are not the estimators of
Section~\ref{sec:models}. They are fitted and evaluated on the same data and
only show how much force-related information each representation carries. The
raw voltages explained \SI{51}{\percent} of the variance (in-sample $R^2$), the
trailing integrals \SI{73}{\percent}, and both together \SI{86}{\percent}
(Figure~\ref{fig:physics}b).

\subsection{Causal memory depth and feature contribution}
\label{sec:resfeat}
\begin{figure}[t]
\FIG{\includegraphics[width=\textwidth]{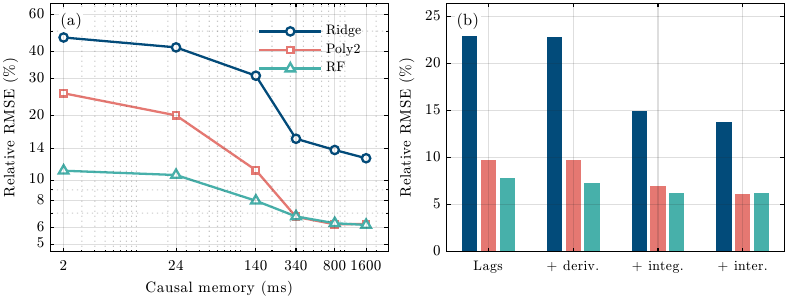}}
{\caption{Feature study under within-speed cross-validation for ridge
regression, the degree-two polynomial (Poly2), and the random forest (RF). (a)
Relative RMSE against total causal memory, with logarithmic axes. The nonlinear
estimators improve up to \SI{800}{\milli\second} and are flat beyond it,
whereas ridge regression keeps improving but remains well above them. (b)
Relative RMSE as the feature blocks are added one at a time, at
\SI{800}{\milli\second} memory. ``Lags'' uses the lagged voltages only, and
``+\,deriv.'', ``+\,integ.'', and ``+\,inter.'' add the causal derivative, the
trailing integrals, and the channel interactions in turn. The trailing integrals
give the largest single improvement for all three estimators}
\label{fig:features}}
\end{figure}

For all three estimators, error decreased as causal memory grew to
\SI{800}{\milli\second} (Figure~\ref{fig:features}a). Beyond that horizon the
nonlinear estimators leveled off, whereas ridge kept improving. Between 340 and
\SI{800}{\milli\second}, Poly2 improved from \SI{6.72}{\percent} to
\SI{6.20}{\percent} and RF from \SI{6.75}{\percent} to \SI{6.27}{\percent},
whereas doubling the memory to \SI{1.6}{\second} left Poly2 practically
unchanged at \SI{6.22}{\percent} and improved RF by only 0.11 percentage points
to \SI{6.16}{\percent}. With only the current sample and its backward
difference, RF still reached \SI{11.06}{\percent}, against
\SI{25.56}{\percent} for Poly2 and \SI{46.72}{\percent} for ridge. Ridge
continued to improve to \SI{12.66}{\percent} at \SI{1.6}{\second} without
approaching the nonlinear estimators.

Lagged voltages alone gave \SI{23.0}{\percent} for ridge, \SI{9.8}{\percent}
for Poly2, and \SI{7.9}{\percent} for RF (Figure~\ref{fig:features}b). Adding
the explicit derivative improved them by 0.2, 0.1, and 0.5 percentage points.
Adding the trailing integrals produced the largest single improvement in every
model, taking ridge from \SI{22.8}{\percent} to \SI{15.0}{\percent}, Poly2
from \SI{9.7}{\percent} to \SI{7.0}{\percent}, and RF from \SI{7.4}{\percent}
to \SI{6.3}{\percent}. Channel interactions then helped the two models that
cannot construct them internally, taking ridge to \SI{13.8}{\percent} and
Poly2 to \SI{6.2}{\percent}, the values of the full set in Table~\ref{tab:models}, and changed the random forest by only 0.04
percentage points. Removing one block at a time from the full set confirmed
this ranking. Without the trailing integrals the error rose to \SI{21.2}{\percent} for
ridge, \SI{8.2}{\percent} for Poly2, and \SI{7.3}{\percent} for RF, more than
without any other block. Adding a leaky integral of each channel improved all
three estimators, ridge to \SI{12.5}{\percent}, Poly2 to \SI{5.9}{\percent},
and RF to \SI{6.0}{\percent}, so ridge still had about twice the error of the
nonlinear estimators.

\begin{table}[t]
\tabcolsep=0pt
\TBL{\caption{Comparison of the eight estimators. Values are mean relative RMSE
(rRMSE) over all folds of each protocol, with $R^2$ reported for the
within-speed protocol. Size is the number of free parameters for the linear and
polynomial models, or the number of decision nodes for the tree ensembles. Best
value in each accuracy column is shown in bold. OLS, ordinary least squares; FROLS,
sparse polynomial selected by forward-regression orthogonal least squares; GPR,
Gaussian process regression; GBT, gradient-boosted trees; Poly2, degree-two
polynomial; RF, random forest; n/a, not applicable\label{tab:models}}}
{\begin{tabular*}{\textwidth}{@{\extracolsep{\fill}}llccccr@{}}\toprule
 & & \multicolumn{2}{@{}c@{}}{\TCH{Within-speed}} & \TCH{Pooled} & \TCH{Unseen} & \\\cmidrule{3-4}
\TCH{Model} & \TCH{Class} & \TCH{rRMSE (\%)} & \TCH{$R^2$} & \TCH{rRMSE (\%)} &
\TCH{rRMSE (\%)} & \TCH{Size} \\\midrule
OLS    & Linear    & 13.84 & 0.9772 & 23.31 & 31.72 & 59 \\
Ridge  & Linear    & 13.84 & 0.9771 & 23.31 & 31.72 & 59 \\
Lasso  & Linear    & 14.18 & 0.9760 & 23.57 & 31.75 & 57 \\
FROLS  & Nonlinear &  8.54 & 0.9912 & 13.06 & 24.42 & 61 \\
GPR    & Nonlinear &  6.63 & 0.9946 &  9.72 & 20.73 & n/a \\
GBT    & Nonlinear &  6.47 & 0.9949 &  6.72 & 17.14 & 12\,800 \\
Poly2  & Nonlinear & \textbf{6.20} & \textbf{0.9953} &  8.14 & 20.83 & 1770 \\
RF     & Nonlinear &  6.27 & \textbf{0.9953} & \textbf{6.20} & \textbf{16.44} & 46\,459 \\
\botrule
\end{tabular*}}
\end{table}

\subsection{Estimator comparison}
\label{sec:rescomp}
The dominant effect was the model class (Table~\ref{tab:models}). Every nonlinear estimator outperformed every linear
one under all three protocols. Within speed, the nonlinear group spanned 6.20
to \SI{8.54}{\percent} while the linear group spanned 13.84 to
\SI{14.18}{\percent}. The gap widened under the pooled protocol, at 6.20 to
\SI{13.06}{\percent} against 23.31 to \SI{23.57}{\percent}, and persisted for
the unseen speed, at 16.44 to \SI{24.42}{\percent} against 31.72 to
\SI{31.75}{\percent}. The best nonlinear estimator reduced the error of the
best linear model by \SI{55}{\percent} within speed, \SI{73}{\percent} pooled,
and \SI{48}{\percent} for the unseen speed. Even the weakest nonlinear
estimator, FROLS, reduced it by 38, 44, and \SI{23}{\percent}. The three linear
models agreed with one another to within 0.4 percentage points despite very
different regularization. With dense lags, ridge improved from 13.84 to
\SI{9.60}{\percent} while RF did not improve (\SI{6.54}{\percent}), so the
sparse lags handicap the linear filter, but dense ridge still had 1.5 times the
error of RF and remained less accurate than every nonlinear estimator.

With folds of contiguous strides, the within-speed error rose by 0.3 to 0.8
percentage points, to \SI{6.58}{\percent} for RF and \SI{6.60}{\percent} for
Poly2, and every nonlinear estimator remained ahead of every linear one under
both repeated protocols. Without belt speed as an input, errors changed by at
most 1.5 percentage points, and RF remained the most accurate estimator, at
\SI{6.25}{\percent} pooled and \SI{16.63}{\percent} for the unseen speed.

\begin{figure}[t]
\FIG{\includegraphics[width=\textwidth]{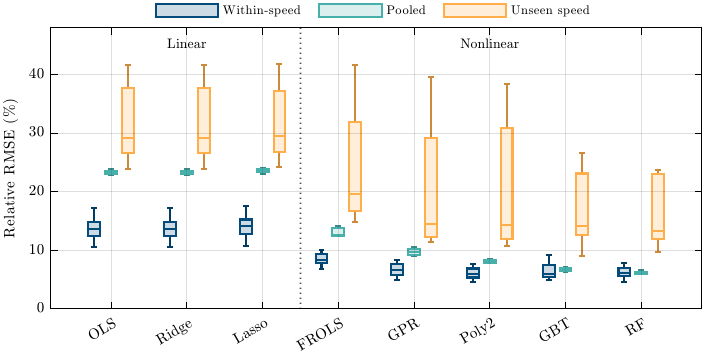}}
{\caption{Per-fold relative RMSE of all eight estimators under the three
evaluation protocols, with the linear group to the left of the dotted line and
the nonlinear group to the right. Each box spans the interquartile range of 25
folds for the within-speed protocol and five folds for the pooled and
unseen-speed protocols, with the median as a line and whiskers to 1.5 times the
interquartile range; outlying folds are not drawn. Model abbreviations as in
Table~\ref{tab:models}}
\label{fig:models}}
\end{figure}

Poly2 attained the lowest within-speed error, at \SI{6.20}{\percent} with
$R^2 = 0.995$ and RMSE \SI{19.6}{\newton}, which is \SI{2.9}{\percent} of body
weight. RF was best under the pooled protocol at \SI{6.20}{\percent} and under
the unseen-speed protocol at \SI{16.44}{\percent}, and it was essentially
unaffected by whether it was trained per speed or across all speeds, at
\SI{6.27}{\percent} against \SI{6.20}{\percent}. The per-fold errors
(Figure~\ref{fig:models}) show the same grouping in every protocol, with the
widest spread at the unseen speed for FROLS, GPR, and Poly2.

\subsection{Statistical comparison}
The paired stride bootstrap supported the separation of the two groups, since
every nonlinear estimator was more accurate than every linear one under all
three protocols (adjusted $p = 0.014$, the smallest attainable value). The
smallest of these differences, between OLS and FROLS, was 5.30 percentage points
(95\,\% interval 5.09 to 5.52) within speed, 10.25 (9.96 to 10.53) pooled, and
7.30 (7.02 to 7.60) for the unseen speed. Within speed, the differences among
Poly2, RF, and GBT were not significant (adjusted $p \ge 0.50$), and their
intervals included zero, for example $-0.07$ ($-0.25$ to 0.12) percentage points
for Poly2 against RF. Poly2 and RF were both more accurate than GPR, and FROLS
was less accurate than all four (adjusted $p = 0.014$). Under the pooled and
unseen-speed protocols, RF was more accurate than every other estimator, by 0.52
(0.33 to 0.72) percentage points over GBT and 1.94 (1.75 to 2.12) over Poly2
pooled, and by 0.70 (0.48 to 0.92) over GBT and 4.40 (4.06 to 4.71) over Poly2
at the unseen speed (adjusted $p = 0.014$). Among the linear models, lasso was slightly less
accurate than OLS and ridge within speed and pooled, by 0.34 and 0.26
percentage points, and at the unseen speed the three differed by less than 0.03
percentage points.

\begin{figure}[t]
\FIG{\includegraphics[width=\textwidth]{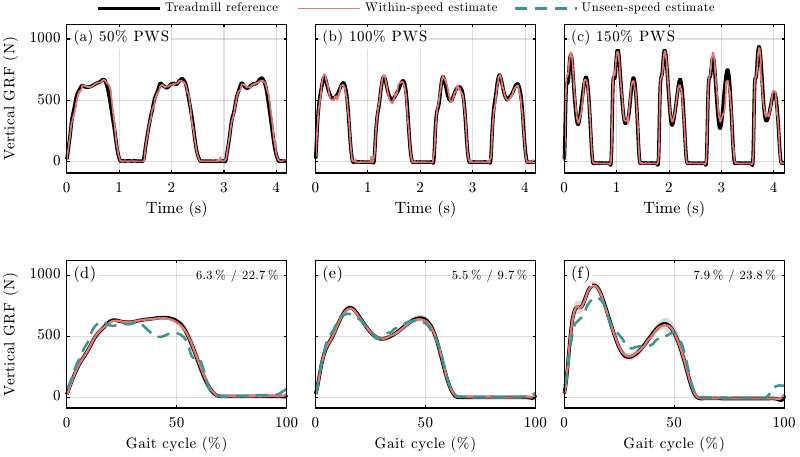}}
{\caption{Estimation quality of the random forest model at three of the five
walking speeds, 50, 100, and \SI{150}{\percent} of the preferred walking speed
(PWS). Panels (a) to (c) show the out-of-fold within-speed estimate (red)
against the treadmill reference (black) over a \SI{4.2}{\second} window.
Panels (d) to (f) average all strides of each speed, with the measured force as
mean $\pm$ SD (black line and grey band), the mean within-speed estimate (red),
and the mean estimate when that speed was excluded from training (dashed
green). Annotations give the within-speed and unseen-speed relative RMSE.
Strides are aligned to the gait cycle for display only, and the gait phase is
never supplied to any model}
\label{fig:pred}}
\end{figure}

\begin{figure}[t]
\FIG{\includegraphics[width=\textwidth]{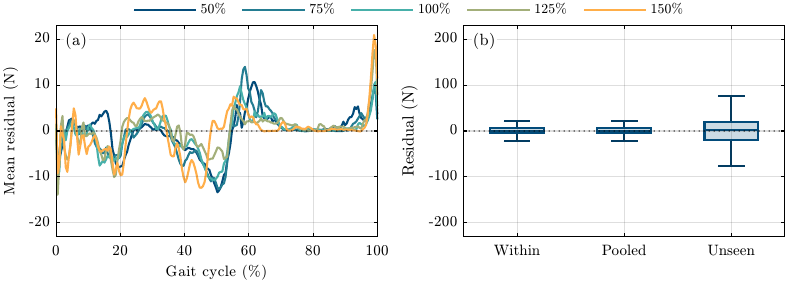}}
{\caption{Residual structure of the random forest estimator, where the residual
is the estimate minus the measured force. (a) Mean residual against gait phase
for each walking speed under the within-speed protocol. Bias reaches up to
\SI{14}{\newton} at the loading and push-off transitions, rises to about
\SI{20}{\newton} at the heel-strike boundary of the cycle at the two fastest
speeds, and is close to zero during swing. (b) Residual distribution for the
three protocols, with boxes giving the interquartile range and whiskers 1.5
times the interquartile range. The spread widens under the unseen-speed
protocol while remaining centered}
\label{fig:res}}
\end{figure}

\subsection{Prediction quality and residual structure}
The RF estimate reproduced the characteristic double-hump stance profile and the
zero force during swing without any stride segmentation
(Figure~\ref{fig:pred}). Error was concentrated in stance, at
\SI{24.3}{\newton}, rather than swing, at \SI{7.2}{\newton}, the mean bias
remained below \SI{0.5}{\newton} at every speed, and the stance peak was
underestimated by \SI{4.2}{\newton} on average. Under the unseen-speed protocol
the estimate remained qualitatively correct but underestimated the peaks at the
slowest and fastest speeds. Per-speed relative RMSE was 9.7 to
\SI{13.3}{\percent} at 75 to \SI{125}{\percent} PWS but rose to
\SI{22.7}{\percent} and \SI{23.8}{\percent} at 50 and \SI{150}{\percent} PWS.

The mean residual against gait phase reached up to \SI{14}{\newton} at the
loading and push-off transitions and was close to zero during swing, and the
residual spread widened from the within-speed to the unseen-speed protocol
without developing a systematic offset (Figure~\ref{fig:res}).

\subsection{Sensitivity to training volume}
\begin{figure}[t]
\FIG{\includegraphics[width=0.62\textwidth]{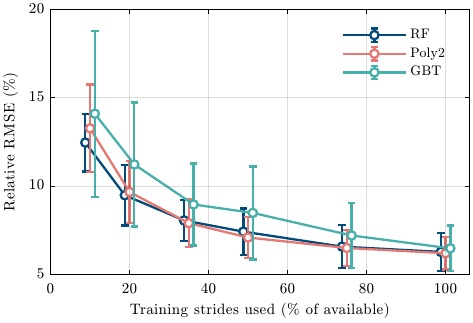}}
{\caption{Accuracy of the random forest (RF), the degree-two polynomial
(Poly2), and gradient-boosted trees (GBT) as a function of the amount of
training data under the within-speed protocol, as mean $\pm$ SD over all 25
folds. \SI{100}{\percent} corresponds to 59 to 100 training strides depending
on speed}
\label{fig:lc}}
\end{figure}

The learning curve was computed for the three most accurate estimators within
speed, RF, Poly2, and GBT, which did not differ significantly from one another.
Averaged over all 25 within-speed folds, the error of RF fell from
\SI{12.5}{\percent} with \SI{10}{\percent} of the available training strides,
eight strides on average, to \SI{6.3}{\percent} with all of them, 82 strides on
average (Figure~\ref{fig:lc}). All three estimators were still improving
between 75 and \SI{100}{\percent} of the training data, RF by 0.30, Poly2 by
0.29, and GBT by 0.73 percentage points.

\subsection{Computational cost}
Inference time per estimate, measured as batch prediction time divided by the
number of test samples on a single processor core and excluding feature
computation, was below \SI{0.6}{\micro\second} for the linear models,
\SI{1.6}{\micro\second} for FROLS, 12 to \SI{15}{\micro\second} for the tree
ensembles, \SI{30}{\micro\second} for GPR, and \SI{45}{\micro\second} for Poly2.
All are far below the \SI{2}{\milli\second} available per estimate at
\SI{500}{\hertz}. These amortized timings are not microcontroller timings, but
the 61 terms of the FROLS model require only a few hundred arithmetic operations
per estimate on precomputed features, which is clearly within reach of a
microcontroller.

\subsection{Block-oriented and linear dynamic models}
\label{sec:resblock}
Simulated over whole walking conditions on the present pipeline, the
Hammerstein-Wiener model reached a mean relative RMSE of \SI{18.3}{\percent}
under the within-speed protocol, with a median over folds of
\SI{11.7}{\percent} and a worst fold of \SI{55.5}{\percent}. The ARX model
reached \SI{24.2}{\percent}, with a worst fold of \SI{33.7}{\percent}. The
output-error model was unstable, with a median of \SI{74}{\percent}, a worst
fold above \SI{5000}{\percent}, and one fold diverging entirely.

\subsection{Start-up and data loss}
\label{sec:resdeploy}
\begin{figure}[t]
\FIG{\includegraphics[width=\textwidth]{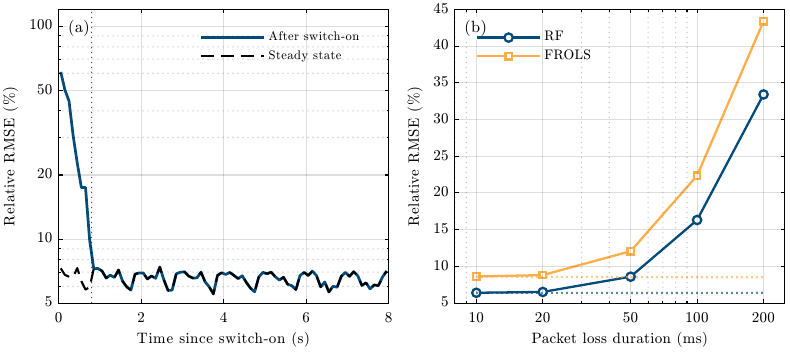}}
{\caption{Behavior in deployment-like conditions under the within-speed
protocol. (a) Relative RMSE of the random forest against the time since
switch-on, averaged over 378 simulated switch-ons at one-second intervals, with
the filters running and only the feature history missing. The dotted line marks
\SI{0.8}{\second}, the memory of the feature set. (b) Relative RMSE of the
random forest (RF) and the sparse polynomial (FROLS) from the start of a lost
packet until \SI{800}{\milli\second} after its end, against the duration of the
loss. Dotted lines give the error of the same samples without loss}
\label{fig:deploy}}
\end{figure}

After switch-on, the RF error fell to within \SI{10}{\percent} of its
steady-state value after \SI{0.80}{\second}, exactly the memory of the feature
set (Figure~\ref{fig:deploy}a), and FROLS settled after the same time. If the
complete processing chain is started during walking, the \SI{0.1}{\hertz}
high-pass filter adds its own settling time, which was \SI{5.7}{\second} for RF
when the filter was initialized from a resting baseline recorded before the
trial.

Losing packets of up to \SI{20}{\milli\second} left the error practically
unchanged (Figure~\ref{fig:deploy}b). For RF, the error over the period from
the start of a gap to \SI{800}{\milli\second} after its end rose from
\SI{6.4}{\percent} without loss to 6.5, 8.6, 16.3, and \SI{33.4}{\percent}
for gaps of 20, 50, 100, and \SI{200}{\milli\second}. FROLS was more
sensitive, reaching 12.1, 22.4, and \SI{43.4}{\percent} for gaps of 50, 100,
and \SI{200}{\milli\second}. Comparable tests are rarely reported for GRF
estimators. Data loss has been studied mainly for inertial motion capture, where
removing 10 to \SI{90}{\percent} of the samples degraded real-time kinematic
estimates unless the missing data were predicted \citep{zhu2024realtime}. A
wireless gait-analysis system reported a data loss of
\SI{0.8}{\percent} \citep{gomezcorrea2025wearable}, and Bluetooth Low Energy
links lose packets unless the transmission is adapted to
them \citep{tipparaju2021mitigation}. The closest analogue to start-up is the
recovery of gait-state estimators for wearable robots after they lose track of
the user \citep{hsu2024robustification}.

\section{Discussion}
\label{sec:discussion}

\subsection{Nonlinearity is the decisive factor}
\label{sec:disc-physics}
One of our primary findings was that the mapping from piezoelectret output to
vertical GRF is strongly nonlinear, and that once enough sensor history is
available, this rather than the choice of regularization or estimator family
determines estimator quality. Three linear models with very different penalty
structures landed within 0.4 percentage points of one another, and every
nonlinear estimator outperformed all three under every protocol. Our first
hypothesis was therefore supported, but the size of the gap depends on how much
freedom the linear model is given. With the eight sparse lags, the linear models
had 1.9 to 3.8 times the error of the best nonlinear estimator. A linear filter
cannot build a smooth impulse response from eight taps, and with a tap every
\SI{8}{\milli\second} ridge improved to \SI{9.60}{\percent}, whereas the same
dense inputs gave RF no advantage. Even then, ridge had 1.5 times the error of
RF. A leaky integral, which carries history beyond the window, likewise left
ridge at about twice the error of the nonlinear estimators, and folds of
contiguous strides left the separation of the two groups unchanged.

The same pattern has been reported for other force sensors. For a single
force-sensing resistor, raising the order of a linear model from two to five
barely improved the fit, whereas a Wiener model with an output nonlinearity
did \citep{saadeh2013identification}. With triaxial thin-film sensors at the
same four plantar sites as ours, Gaussian process regression reduced the
vertical error of multiple linear regression by more than half, although on
stance-normalized inputs \citep{yamaguchi2023prediction}. The need for
nonlinearity is not universal, however. A linear model of segment
accelerations estimated walking GRF from inertial sensors as well as a NARMAX
benchmark \citep{shahabpoor2018real}, and linear regression matched a
quantile regression forest for peak vertical force from sacral
acceleration \citep{alcantara2021sacral}. For pressure insoles, whose output
follows the load, the vertical GRF was close to linear in the pressure map,
and the choice of model mattered little \citep{bergamo2023individualized}. This
suggests that the nonlinearity
here comes from the sensor and from the sample-wise target rather than from
gait itself.

Our second hypothesis was supported for the integrals and only partly for the
derivative. The trailing integrals were the most valuable block for each of
the three estimators examined, whether the blocks were added or removed, as
expected from the transduction principle, since integrating a
force-rate signal recovers force. The derivative contributed little, 0.1 to 0.5
percentage points when added to the lagged voltages, but we cannot attribute
that to physics alone. The backward difference $V_c(t)-V_c(t-1)$ is almost a
linear combination of the lags at 0 and \SI{4}{\milli\second}, so for the
linear models it is nearly redundant by construction. For RF, which can use it
nonlinearly, it was worth 0.5 percentage points. The trailing integrals restore,
through signal processing, the static component that the transduction
discards \citep{seco2025static}. Hardware can recover that component
instead \citep{kim2021static}, but compensation that accumulates the signal
drifts linearly with any residual offset \citep{chen2023development}, which
bounded integration windows avoid. Piezoelectric film signals in an insole have
likewise been integrated before regression \citep{yabu2023estimation}, and rate
and level information have been combined in a linear model for a 3D-printed
pneumatic insole \citep{vu2025printed}.

Our third hypothesis held as well, although with less margin than we expected.
Accuracy improved up to \SI{800}{\milli\second} of causal memory and changed by
at most 0.11 percentage points at \SI{1.6}{\second}. That horizon is shorter than the
shortest mean stride in the recording, \SI{881}{\milli\second} at
\SI{150}{\percent} PWS, but only by about \SI{10}{\percent} at that speed, so
for faster gait than tested here the requirement may approach a full stride.
Below that horizon memory mattered substantially. With only the current sample
and its backward difference, the random forest error was 1.8 times its
\SI{800}{\milli\second} value.

Capturing this nonlinearity does not require a neural network. A
plain degree-two polynomial of the features matched the best tree
ensemble within speed, and a 61-term polynomial retained most of the accuracy
at negligible computational cost.

\subsection{Comparison with the whole-stride CNN}
\label{sec:disc-cnn}
The CNN of \citet{mohseni2025ferroelectret} achieved an average relative RMSE of
\SI{9.24}{\percent} on the same recording. The comparison is not like for like
in four respects, all of which favor the earlier result. The CNN used the whole
stride, including samples later than the one estimated. Its output index
coincided with the gait phase, so the position within the stride was supplied
implicitly. Its per-speed models were trained sequentially from the slowest
speed upward, each initialized from the previous one. And its inputs were
filtered in both directions. A causal estimator without neural components
therefore achieves error in the same range as the whole-stride CNN while
solving a harder and directly deployable version of the problem.

\begin{table}[t]
\tabcolsep=0pt
\TBL{\caption{Insole-based vertical GRF estimation studies. Accuracy values use
different normalizations and are not directly comparable
(Section~\ref{sec:disc-lit}). ``Stance-norm.'', ``step-norm.'', and
``contact-norm.'' denote estimators that resample each step to a fixed length
and therefore need the end of the step. ANN, artificial neural network; BiLSTM,
bidirectional long short-term memory network; BW, body weight; CNN,
convolutional neural network; comp., compensation; FSR, force-sensitive
resistor; GPR, Gaussian process regression; IMU, inertial measurement unit;
LSTM, long short-term memory network; MAE, mean absolute error; ML, machine
learning; MLR, multiple linear regression; NRMSE, RMSE normalized by the signal
range; RF, random forest; rRMSE, RMSE normalized by the mean force; SVR,
support vector regression; n/r, not reported; n/a, not applicable.
$^{a}$Causal model structure with offline drift removal from the inputs;
vertical force, stride-averaged. $^{b}$Sample-wise estimator; direction of the
input filtering not reported. $^{c}$Single walking speed. $^{d}$Late stance,
where the two models differed most. $^{e}$Zero-lag input filtering.
$^{f}$Reference was a commercial pressure insole, not a force
plate. $^{g}$Mean over the three force components. $^{h}$Test speed between
the training speeds\label{tab:lit}}}
{\footnotesize
\begin{tabular*}{\textwidth}{@{\extracolsep{\fill}}lllcll@{}}\toprule
\TCH{Study} & \TCH{Sensor} & \TCH{Estimator} & \TCH{Causal} &
\TCH{Accuracy} & \TCH{Unseen speed} \\\midrule
This work & Printed piezoelectret & RF, polynomial & Yes & $R^2=0.995$, 6.3\% & 16.4\% rRMSE \\
\citet{mohseni2025ferroelectret} & Printed piezoelectret & 1-D CNN & No & $R^2>0.99$, 9.2\% & n/r \\
\citet{willemstein2025feasibility} & Printed piezoresistive & Hammerstein-Wiener & Yes$^{a}$ & $R^2=0.94$, NRMSE 6.1\% & n/r \\
\citet{choi2018design} & Commercial FSR & ANN & Yes & RMSE 31--34\,N$^{f}$ & n/r \\
\citet{oubre2021estimating} & FSR, knee angle & Supervised ML & Yes & NRMSE $<$5\% & n/r \\
\citet{yabu2023estimation} & FSR, piezo film & SVR & Yes$^{b}$ & NRMSE 8\% & n/r \\
\citet{wachtel2017design} & Pneumatic & Hysteresis comp. & Yes & RMSE 186--202\,N walking & n/r \\
\citet{kammoun2024comparison} & Pressure insoles & Classical vs deep & Yes & RF best of six & n/r \\
\citet{eguchi2023estimation} & Insole pressure & GPR & Yes$^{b}$ & $<$6.4\%\,BW & n/r \\
\citet{bergamo2023individualized} & Pressure insoles & CNN, frame-wise & Yes$^{b}$ & 4.8\%\,BW & 4.8\%\,BW$^{h}$ \\
\citet{olugbon2025reliable} & Smart insole, IMU & ANN, RF, BiLSTM & n/r & 2.4\%\,BW & n/r \\
\citet{zhang2025estimation} & Capacitive, IMU & Attention network, frame-wise & Yes$^{b}$ & NRMSE 4.2\%$^{g}$ & n/r \\
\citet{sorrentino2020novel} & Capacitive array & Static calibration & Yes & 85--95\,N walking & n/r \\
\citet{rosquist2017estimation} & Piezo-responsive foam & Fourier + linear, stance-norm. & No & MAE 15.4\,N & n/a$^{c}$ \\
\citet{jacobs2015estimation} & Pneumatic bladders & ANN, sample-wise & Yes$^{b}$ & NRMSE 2.9--3.5\% & n/r \\
\citet{eguchi2020estimation} & FSR & Static constrained linear & Yes & $<$10\%\,BW & n/r \\
\citet{honert2022estimating} & Pressure insole & Linear vs BiLSTM, step-norm. & No & NRMSE 5.6 vs 4.0\%$^{d}$ & n/r \\
\citet{hajizadeh2023predicting} & Pressure insole & LSTM, stance-norm. & No & NRMSE 5.5\% & n/r \\
\citet{yamaguchi2023prediction} & Triaxial thin film & MLR vs GPR, stance-norm. & No & NRMSE 11.8 vs 5.2\% & n/r \\
\citet{weidensager2024estimating} & Pressure insole & ANOVA approximation & Yes & rRMSE 10.6--24.4\% & n/r \\
\citet{carter2024consumer} & FSR insole, IMU & BiLSTM, contact-norm. & No & NRMSE 3.2\% & n/r \\
\citet{vu2025printed} & Printed pneumatic & Linear, pressure + rate & No$^{e}$ & 8.3\%\,BW & n/r \\
\botrule
\end{tabular*}}
\end{table}

\subsection{Comparison with insole literature}
\label{sec:disc-lit}
Table~\ref{tab:lit} places our result among insole-based GRF studies. Direct
numerical comparison is not meaningful, because reported accuracies are
normalized in at least three incompatible ways, by body weight (\%\,BW), by the
signal range (NRMSE), or by the mean measured force (rRMSE), and the studies
differ in activity, participant count, and whether the estimator is causal. We
therefore use the table to situate the approach rather than to rank it. Only
\citet{weidensager2024estimating} normalize by the mean force as we do. With a
memoryless model of eight plantar pressures and person-specific training, they
reported 10.6 to \SI{24.4}{\percent} for speeds from 3 to
\SI{9}{\kilo\meter\per\hour}, with all speeds represented in training.

Four observations nonetheless hold. First, the closest methodological
comparison is the personalized Hammerstein-Wiener models of
\citet{willemstein2025feasibility}, which also used four 3D-printed sensors
without commercial components. For the vertical force they reported $R^2=0.94$
and a range-normalized RMS error of \SI{6.1}{\percent} (\SI{51}{\newton}) on
stride-averaged waveforms, rising to \SI{104}{\newton} on the continuous time
series, which is the signal a controller would receive. Their model structure
was causal, but the slow drift was removed from the inputs offline. Our causal
within-speed RMSE on the continuous signal is \SI{19.6}{\newton}. That study
evaluated nine participants against one here, with different sensors and body
masses, so we read the comparison as showing that the approach is competitive
rather than better. The other self-generating sensors used for this task,
piezo-responsive foams, were evaluated with stance-normalized regression in
walking, with a mean absolute vertical error of \SI{15.4}{\newton} for nine
participants at one speed \citep{rosquist2017estimation}, and with stride-level
outputs in running, where active peak force and impulse were predicted with
errors of 2 to \SI{7}{\percent} but loading rates with errors of 22 to
\SI{29}{\percent} \citep{seeley2020predicting}.

Second, the lowest errors in the table come from estimators that see the
whole step. Bidirectional recurrent networks on contact-normalized steps reached
\SI{3.2}{\percent} of the force range \citep{carter2024consumer}, a recurrent
network applied to whole stance phases resampled to 101 points reached
\SI{5.5}{\percent} of the range in walking \citep{hajizadeh2023predicting}, and
Gaussian process regression on resampled stance phases reached
\SI{5.2}{\percent} \citep{yamaguchi2023prediction}. These estimators solve the
same easier problem as the earlier CNN (Section~\ref{sec:disc-cnn}). Among
sample-wise estimators, a neural network on eight pneumatic bladders reached
2.9 to \SI{3.5}{\percent} of the range within a session but
\SI{11.5}{\percent} on another day \citep{jacobs2015estimation}, a gap that a
single-session study like ours cannot reveal.

Third, the finding that classical regression is competitive with, or superior
to, deep learning is not unique to this sensor. \citet{kammoun2024comparison}
compared three classical and three deep methods on pressure insoles across six
activities and found random forests the most effective overall, and
\citet{oubre2021estimating} reached below \SI{5}{\percent} normalized error with
supervised learning on force-sensitive resistors. A bidirectional recurrent
network outperformed per-condition linear models in all conditions, with the
largest vertical difference in late stance \citep{honert2022estimating}, and a
scoping review of 36 running studies found that deep networks, although the
most common choice, gave accuracies similar to classical
regression \citep{oliveira2026use}. Our result adds a piezoelectric, force-rate
sensing modality to that pattern and supplies a mechanistic reason for it,
namely that the informative transformation is an integration rather than a
learned temporal filter.

Fourth, and most relevant to deployment, speed generalization is rarely
reported. Of the studies in Table~\ref{tab:lit}, only
\citet{bergamo2023individualized} tested at a walking speed excluded from
training, and that speed lay between the training speeds. For our insole, such
intermediate speeds gave 9.7 to \SI{13.3}{\percent}, against 22.7 and
\SI{23.8}{\percent} at the slowest and fastest speeds, which lie outside the
training range. Other studies report inter-participant
generalization \citep{olugbon2025reliable} or several
activities \citep{eguchi2023estimation,kammoun2024comparison}, both of which are
valuable, but the speed axis is typically covered by training on all speeds
that are later tested \citep{honert2022estimating,weidensager2024estimating}.
A linear insole model learned without a force plate was valid only within a
range of stance durations \citep{eguchi2020estimation}, and no running study
has validated treadmill-trained models overground \citep{oliveira2026use}. Our
unseen-speed result of \SI{16.4}{\percent} against \SI{6.3}{\percent} within
speed suggests that within-speed accuracy overstates readiness for everyday use,
where walking speed varies continuously.

\subsection{Block-oriented models}
\label{sec:blockoriented}
Hammerstein-Wiener models, the structure that \citet{willemstein2025feasibility}
applied successfully to a piezoresistive insole, were about three times less
accurate than the best feature-based nonlinear estimators on this sensor, at
\SI{18.3}{\percent} against 6.2 to \SI{6.6}{\percent} within speed
(Section~\ref{sec:resblock}). Their median fold, \SI{11.7}{\percent}, was
better than the linear feature models, but the worst fold reached
\SI{55.5}{\percent}, and a gap of this size between median and worst case is
the signature of an estimator that sometimes converges to a poor local
optimum. The ARX and output-error models were worse still under simulation,
which is the only admissible evaluation here because no force signal is
available to feed back at deployment.

The likely explanation is structural. A Hammerstein-Wiener model applies one
static nonlinearity per input channel, sums the channels through linear
dynamics, and applies a single output nonlinearity. It therefore cannot
represent interactions between channels, which contributed substantially for
this insole (Figure~\ref{fig:features}b). A sensor whose output tracks force
directly, rather than its derivative, is a considerably better match to that
block structure.

\subsection{Practical guidelines}
\label{sec:guidelines}
The structure of the comparison, in which we varied one factor at a time across
three protocols, supports several recommendations for future insole designs and
estimators. We state them with their supporting evidence and their scope of
validity. Because they rest on one participant walking steadily on a treadmill,
they are hypotheses to be confirmed across wearers and conditions rather than
established rules.

\paragraph{G1. Features matched to the transduction}
For a rate-sensitive element such as a piezoelectret or a piezoelectric film,
we recommend integrating the signal. Trailing integrals were the most valuable
feature block for each of the three estimators examined, taking ridge
regression from 22.8 to \SI{15.0}{\percent} and the random forest from 7.4 to
\SI{6.3}{\percent}. Model choice mattered more still, since on lagged voltages
alone the random forest reached \SI{7.9}{\percent} against \SI{23.0}{\percent}
for ridge, but the feature is inexpensive, interpretable, and transfers
to any estimator. An explicit derivative added comparatively little because the
sensor already differentiates. For a resistive element, whose output tracks
force directly, the opposite may hold.

\paragraph{G2. A fair linear baseline}
The gap between linear and nonlinear estimators dominated every other design
choice, but only a fair baseline measures it correctly. A static linear map
would make the comparison meaningless, and even a dynamic one needs enough
taps. Sparse lags suit a nonlinear estimator, which barely changed with dense
inputs, but they handicap a linear filter. Dense taps took ridge from 13.84 to
\SI{9.60}{\percent} and shrank the gap to RF from a factor of 2.2 to 1.5. We
therefore recommend giving the linear baseline a dense finite-impulse response
over the same window and attributing to functional form only the gap that
remains.

\paragraph{G3. Estimator selection by deployment constraint}
Within speed, the differences among Poly2, RF, and GBT were a few tenths of a
percentage point and not significant, so ranking them on that number alone is
not meaningful. They differ in other respects. Random forests were
significantly the most robust to a change of speed, the polynomial model is
solved in closed form, and the 61-term FROLS model was almost three orders of
magnitude smaller than the random forest at a cost of 2.3 percentage points. We
recommend reporting the criterion that matters for the intended use.

\paragraph{G4. Memory in physical time}
We recommend truncating every feature block, not only the lags, when measuring
memory, since a trailing integral carries history of its own. Measured this
way for three estimators, \SI{800}{\milli\second} of memory was sufficient
here, and \SI{1.6}{\second} changed the error by at most 0.11 percentage
points. Reporting memory in milliseconds rather than as
a fraction of the gait cycle makes it directly usable as an embedded design
constraint and keeps it valid across walking speeds.

\paragraph{G5. Stride-grouped folds and a harder protocol}
At the \SI{500}{\hertz} sampling rate, adjacent samples correlate at $r>0.998$,
so random sample-wise splitting measures interpolation rather than prediction.
Beyond that, within-speed cross-validation on a cyclic task is an optimistic
protocol. Folds of contiguous strides raised the within-speed error only by 0.3
to 0.8 percentage points here, whereas holding out an entire speed increased
the error of every estimator by a factor of 2.2 to 3.4 and reordered their
ranking, so we recommend reporting at least one protocol harder than random
splitting.

\paragraph{G6. Start-up and data path}
A causal estimator is valid only once its history is filled, so the memory
requirement is also a start-up delay, \SI{0.8}{\second} here. Filters with long
time constants, such as the \SI{0.1}{\hertz} high-pass filter, add their own
settling time if the whole chain starts during walking, which initializing the
filter from a stored resting baseline shortens. For wireless insoles, holding
the last received value bridged losses of up to \SI{20}{\milli\second} at
negligible cost, but after longer losses the estimate should be flagged as
invalid for one memory length.

\subsection{Limitations}
The principal limitation is that the dataset contains a single participant, so
the accuracy values are personalized-model performance, and no protocol
reported here tests generalization to a new wearer. The structural findings
concern the relationship between a sensing principle and its estimator, which
makes them less tied to the participant than the accuracy values, but they
still require confirmation across participants, because body weight, foot-sole
stiffness, and gait pattern all change the sensor
amplitude \citep{latsch20243d,latsch2025sensor}. Personalized models have been
suggested to outperform generalized ones for this class of
insole \citep{willemstein2025feasibility}, so a per-user model is a defensible
choice, but each user then has to be recorded once on a force plate or
instrumented treadmill to train it. Calibration without a force plate, from
single-leg stance or from body weight, has been shown for pressure
insoles \citep{eguchi2020estimation,zelik2026novel} and would be the natural
route for this sensor as well.

The recording also covers a single session. Accuracy across days was not
tested, and it degrades for other insoles. Range-normalized vertical error rose
from about 3 to \SI{11.5}{\percent} on a different day for a pneumatic
insole \citep{jacobs2015estimation}, the continuous vertical error of a
3D-printed piezoresistive insole was \SI{13.6}{\percent} of the force range a
week after identification \citep{willemstein2025feasibility}, and even
commercial force-estimating insoles need a correction for drift during
use \citep{davidson2026validating}. Moreover, the recording contains only
steady treadmill walking. Starts, stops, turns, and changes of speed, during
which the causal window holds a history that does not repeat from stride to
stride, were not tested, although a controller has to handle them.

Finally, the feature design addresses the transduction principle only. The
insole also behaves nonlinearly for mechanical reasons, because the polymer is
viscoelastic and its sensitivity depends on the stiffness of the material it is
loaded through, by up to a factor of six between a metal platen and a
tissue-like interface \citep{latsch20243d}. The nonlinear estimators presumably
absorb part of these effects from the reference force, but how much, and how
well this transfers to feet of different stiffness, remains open. Inverting a
viscoelastic model of the sensor before regression \citep{laaraibi2023flexible},
or read-out circuits that reduce drift and
hysteresis \citep{matute2018novel,paredesmadrid2018self}, could precede the
causal estimators studied here.

Overall, the findings most likely to transfer are structural rather than
numerical. They
concern the relationship between a rate-sensitive transduction principle and
the estimator built on it, and they can be tested on any insole whose sensing
element shares that principle.

\section{Conclusion}
\label{sec:conclusion}

We estimated the vertical GRF from a 3D-printed piezoelectret insole at every
sample, using only the preceding \SI{800}{\milli\second} of sensor data and no
gait-phase information, which is the form a wearable controller needs. What
governed accuracy in that setting was the match between the transduction
principle and the signal representation. Because a piezoelectret responds to the
rate of change of force, the informative transformation is an integration.
Trailing integrals of the sensor voltage were the most valuable feature block
for each of the three estimators examined, an explicit derivative added little,
and \SI{800}{\milli\second} of causal memory was sufficient.

Given that representation, nonlinearity was essential. Every nonlinear estimator
outperformed every linear one under identical memory, and even with dense taps
the best linear filter had 1.5 times the error of the random forest. The
specific nonlinear estimator mattered far less, so it can be chosen by
deployment constraint. A random forest reached \SI{6.3}{\percent} relative RMSE
within speed and \SI{16.4}{\percent} at a speed excluded from training, and a
61-term polynomial reached \SI{8.5}{\percent} at a size suited to a
microcontroller.

The gap between within-speed and unseen-speed accuracy, rarely reported in this
literature, is the main obstacle to everyday use. Future work will extend the
dataset to multiple participants and sessions, address the scaling of sensor
amplitude with speed, include the leaky integral, which improved all three
estimators examined, in the full comparison, and run the compact estimator on a
microcontroller inside the control loop of a wearable device.

\begin{Backmatter}

\paragraph{Acknowledgments}
The generative AI tool Claude (Anthropic, \url{https://claude.ai}) was used
between August and November 2026 to edit the manuscript text and check the
references. The authors reviewed all output and take full responsibility for
the content of this article.

\paragraph{Funding Statement}
This work was supported by the Deutsche Forschungsgemeinschaft (DFG) (grant
numbers 509096131, 450821862) within the Research Training Group 2761
LokoAssist.

\paragraph{Competing Interests}
The authors declare none.

\paragraph{Data Availability Statement}
The walking dataset analyzed in this study is publicly available
\citep{latsch2024dataset}. The analysis code that reproduces every result,
table, and figure is available from the corresponding author on reasonable
request.

\paragraph{Ethical Standards}
The research meets all ethical guidelines, including adherence to the legal
requirements of the study country. Approval of all ethical and experimental
procedures and protocols was granted by the Ethics Committee of Technische
Universit\"at Darmstadt, and the work was performed in line with the
Declaration of Helsinki. The participant gave written informed consent prior to
the measurements.

\paragraph{Author Contributions}
Conceptualization: O.M.; B.L.; M.K. Methodology: O.M. Software: O.M. Formal
analysis: O.M.; J.S.; M.S.; B.L.; M.K. Investigation: J.S.; M.S.; B.L. Data
curation: O.M.; B.L. Visualization: O.M. Writing original draft: O.M. Writing
review and editing: all authors. Supervision: M.K. Funding acquisition: M.K.
All authors approved the final submitted draft.

\printbibliography

\end{Backmatter}

\end{document}